\documentclass[10pt,twocolumn,letterpaper]{article}
\usepackage[pagenumbers]{cvpr}

\usepackage{cuted} 

\usepackage{currfile} 

\usepackage{caption} 

\usepackage{booktabs}
\usepackage{enumitem}
\usepackage{amsmath,amssymb} 
\usepackage{graphicx}
\usepackage{xcolor}
\usepackage[table]{xcolor}
\usepackage{xspace}
\usepackage{balance}
\usepackage[export]{adjustbox}
\definecolor{cvprblue}{rgb}{0.21,0.49,0.74}
\usepackage[pagebackref,breaklinks,colorlinks,allcolors=cvprblue]{hyperref}

\newcommand{\method}{CALI\xspace}   
\newcommand{\did}{$\Delta z$-ID\xspace}  
\newcommand{\Rc}{R^2_{\mathrm{ctrl}}}   
\newcommand{\Rx}{R^2_{\mathrm{exo}}}    

\def\confName{CVPR}
\def\confYear{2027}

\title{Invariance Is Not Enough:\\Action-Grounding for Distractor-Robust Planning with JEPA World Models}

\author{Jing Li\\
York University, Toronto, Canada\\
\and
Ziying Song\\
Nanyang Technological University, Singapore\\
}

\begin{document}
\maketitle
\begin{abstract}
Action-conditioned joint-embedding predictive architectures (JEPAs) plan by comparing predicted latent outcomes with a goal embedding. Yet visual motion outside the agent's control can change latent costs without changing the physical effects of an action. We examine this mismatch in JEPA world models and find two failures. In a controlled testbed, predictable distractors can displace control-state information from the latent. On benchmark PushT, visually consistent representations can still assign poor costs to candidate plans even when the control state remains decodable. These findings suggest that invariance to appearance alone cannot ensure action-relevant planning geometry. 
We propose \emph{Control-Aware Latent Invariance} (\method), which combines predictive equivalence across distractor views with a training-only inverse-dynamics objective on latent changes. On both seen and held-out visual distractors, CALI achieves more than 90\% planning success on PushT and Two-Room without modifying the planner.
A simulator-grounded plan-ranking test reveals failures missed by cross-view agreement and linear state probes. Together, these results show that distractor tolerance and preservation of action-conditioned latent costs are complementary requirements for reliable planning.
\end{abstract}
\vspace{-15pt}

\begin{figure}[t]
\centering
\includegraphics[width=\linewidth]{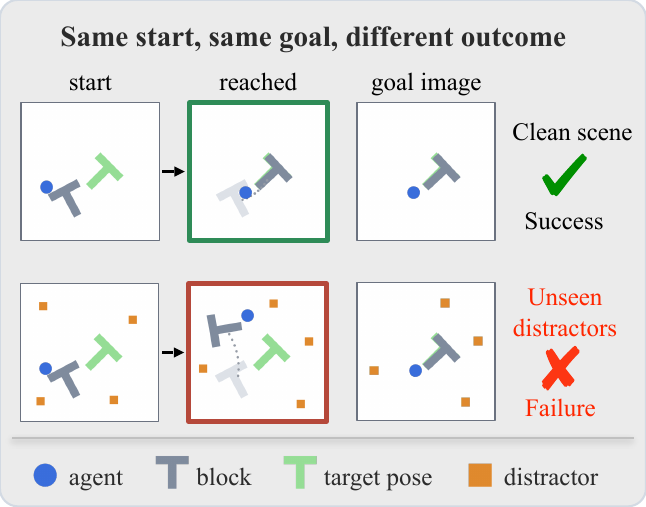}
\vspace{-1.4em}
\caption{\textbf{Visual distractors disrupt JEPA planning.}
In PushT, the agent pushes a block toward a pose specified by a goal image.
Clean-trained LeWM succeeds in 92\% of episodes on clean observations
but only 17\% with unseen background sprites. The agent, goal, and
physics are unchanged (\cref{tab:success}).}
\vspace{-12pt}
\label{fig:teaser}
\end{figure}

\section{Introduction}
\label{sec:intro}

\smallskip\noindent\textbf{Background and motivation.}
Joint-embedding predictive architectures (JEPAs) predict representations
rather than reconstructing pixels~\cite{lecun2022path,assran2023ijepa,bardes2024vjepa}.
With action conditioning, an encoder represents the current image and a
predictor estimates the outcomes of candidate actions. A planner then
selects the outcome closest to a goal embedding. This approach supports
planning with pretrained features~\cite{zhou2024dinowm,assran2025vjepa2}
and with models trained directly from pixels, including
PLDM~\cite{sobal2025pldm} and LeWorldModel (LeWM)~\cite{maes2026lewm}.
Yet accurate prediction and global non-collapse do not ensure that latent
distances distinguish actions according to their physical consequences.

\smallskip\noindent\textbf{Visual distractors expose the mismatch.}
LeWM uses next-embedding prediction with SIGReg~\cite{balestriero2025lejepa}
and performs well on clean images. Real scenes also contain motion that
the agent does not cause, such as moving people, shadows, and displays.
On PushT, non-occluding background sprites reduce clean-trained LeWM
success from 92.0\% to 16.9\% without changing the physical task
(\cref{fig:teaser}). 
In a separate diagnostic PushT testbed, we examine whether
the latent representation retains information about the
controllable physical state. Under predictable distractors,
the control-state linear-probe $R^2$ drops from 0.65 to
0.04, while planning success falls from 47\% to 1\%,
despite inverse-dynamics supervision (\cref{sec:capture}).
The benchmark exhibits a different failure. Control state
remains decodable, but latent costs misrank candidate plans.
Together, these findings reveal two requirements for latent
planning: preserving controllable-state information and
distinguishing actions by their physical consequences.
The first does not guarantee the second.

\begin{figure*}[t]
\centering
\includegraphics[width=\linewidth]{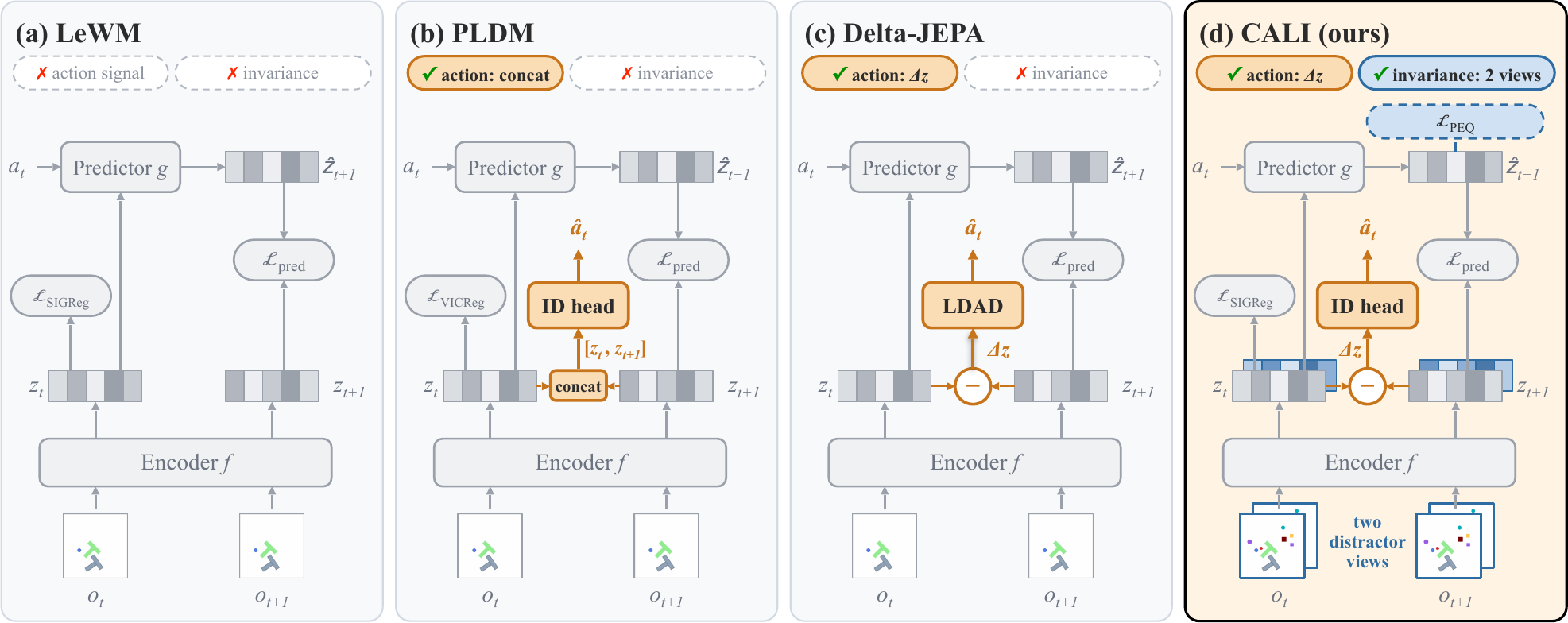}
\vspace{-1.2em}
\caption{\textbf{Comparison of training objectives for JEPA world models.}
(a)~LeWM~\cite{maes2026lewm} learns through latent prediction and SIGReg.
(b)~PLDM~\cite{sobal2025pldm} predicts actions from paired latents.
(c)~Latent-change inverse dynamics~\cite{zhang2026deltajepa}
predicts actions from differences between consecutive latents.
(d)~\method combines cross-view predictive equivalence
with latent-change action grounding. The action
head is used only during training, leaving planning unchanged
(\cref{fig:method}).}
\vspace{-12pt}
\label{fig:comparison}
\end{figure*}

\smallskip\noindent\textbf{Why invariance is not enough.}
Learning to ignore distractors does not necessarily preserve the
differences between actions. Two views of the same physical trajectory
may produce consistent predictions even when different candidate
actions receive similar latent costs. Explicit \emph{predictive
equivalence} (PEQ) can strengthen agreement across views without
ensuring that predicted costs reflect physical plan outcomes.
Matching future rollouts may also admit predictions that respond
weakly to actions. Our ablations examine this shortcut
(\cref{sec:ablations}), and the ranking test asks whether latent
costs order candidate plans according to their physical consequences
(\cref{sec:diagnostic}).

\smallskip\noindent\textbf{Our approach.}
We propose \emph{Control-Aware Latent Invariance} (\method), which combines predictive equivalence across distractor views with action grounding on latent changes.
As a method comparison, \cref{fig:comparison} contrasts LeWM's prediction objective, PLDM's paired-latent action decoding, latent-change action decoding, and CALI's combined training signal. CALI learns from two renderings of the same physical transitions with independently moving distractors. 
PEQ aligns corresponding states and predicted changes across the views. An inverse-dynamics head (\did) predicts the executed action from $z_{t+1}-z_t$, encouraging latent transitions to retain information about controlled changes. Paired views encourage tolerance to visual motion outside the agent's control. The auxiliary head is used only during training. At test time, the same encoder and predictor support the original CEM planner.

\smallskip\noindent\textbf{Contributions.}
Our finding is that visual invariance and action
grounding serve different purposes in latent planning. Agreement between views doesn't ensure that candidate actions remain distinguishable. We make three contributions.
\begin{itemize}[leftmargin=*,itemsep=1pt,topsep=2pt]
\item Identify two planning failures under distractors. The controlled
testbed loses decodable control information, while benchmark PushT
retains decodable state but produces unreliable latent costs.
\item Establish the complementary role of action grounding. CALI improves held-out success over PEQ alone from 72.2\% to 90.2\% on PushT and from 86.5\% to 90.3\% on Two-Room. It also achieves higher mean success than augmentation+\did on seen distractors in both tasks, with comparable performance on held-out distractors.
\item Reveal a gap between visual consistency and planning quality. Among distractor-trained models, cross-view agreement approaches one while planning success varies considerably. A simulator-grounded ranking analysis exposes differences that agreement alone cannot explain.
\end{itemize}
\section{Related Work}
\label{sec:related}

\smallskip\noindent\textbf{Latent world models for planning.}
World models can support planning through imagined trajectories and learned rewards~\cite{hafner2019planet,hafner2020dreamer,hafner2023dreamerv3,hansen2024tdmpc2}.
Joint-embedding predictive architectures (JEPAs) instead learn to predict latent representations~\cite{lecun2022path,assran2023ijepa,bardes2024vjepa}.
Recent models use pretrained features for goal-conditioned planning~\cite{zhou2024dinowm,assran2025vjepa2} or train the encoder and dynamics jointly with representation regularization~\cite{sobal2025pldm,maes2026lewm}.
We build on LeWM and its public evaluation framework~\cite{maes2026lewm,maes2026swm}.

\smallskip\noindent\textbf{Preserving action-relevant latent structure.}
Avoiding global collapse does not guarantee that a latent representation preserves distinct physical states or their action-conditioned futures.
PhyLatent studies these failures with several auxiliary objectives, including simulator-state grounding~\cite{zeng2026phylatent}.
Spectral supervision encourages the encoding of relevant object geometry~\cite{zhu2026spectral}, while DA-LeWM uses inverse dynamics and goal-action objectives~\cite{wang2026dalewm}.
Inverse dynamics is an established source of action supervision~\cite{agrawal2016poke,pathak2017icm}.
PLDM predicts actions from paired latents~\cite{sobal2025pldm},
and prior work also predicts actions from latent
differences~\cite{zhang2026deltajepa}.
SMWM uses inverse dynamics to prevent collapse~\cite{ivashkov2026smwm}, and subsequent work examines its preservation of controllable modes~\cite{toso2026preserving}.
We study how action supervision interacts with
distractor-invariant training and whether the resulting
latent costs distinguish candidate plans according to
their physical outcomes.

\smallskip\noindent\textbf{Visual distractors, invariance, and controllability.}
Predictive representation learning may retain visual features that are easy to forecast but irrelevant to action selection~\cite{sobal2022joint}.
Visual distraction has also been studied in control~\cite{stone2021distracting,tomar2021pixel}.
Robustness methods include image augmentation~\cite{laskin2020rad,kostrikov2021drq,hansen2021svea}, contrastive and bisimulation-based objectives~\cite{srinivas2020curl,zhang2021dbc}, and models that separate controlled from exogenous dynamics~\cite{pan2022isodream,wang2022denoised}.
JEPA-Bisim learns control-relevant state equivalence~\cite{toso2026learning}.
CF-JEPA separates controllable and uncontrollable latents~\cite{byrd2026cfjepa}, LRC-JEPA models predictive dynamics apart from visual context~\cite{huang2026lrcjepa}, and Dueling World Models isolates an action-sensitive channel~\cite{li2026dueling}.
Rather than introducing a new latent factorization, CALI combines predictive equivalence with action grounding while retaining LeWM's planner.

\smallskip\noindent\textbf{Evaluating representations for planning.}
Prediction error and linear decodability do not always reflect control quality~\cite{lambert2020objective}.
DA-LeWM measures \emph{decision-metric alignment} by comparing latent plan-cost rankings with physical outcomes, including random and CEM-stage candidates~\cite{wang2026dalewm}.
We use a related simulator-grounded test with nearby and random candidate plans, and compare its findings with cross-view agreement and closed-loop success.

\section{Method}
\label{sec:setup}

\begin{figure*}[t]
\centering
\includegraphics[width=\linewidth]{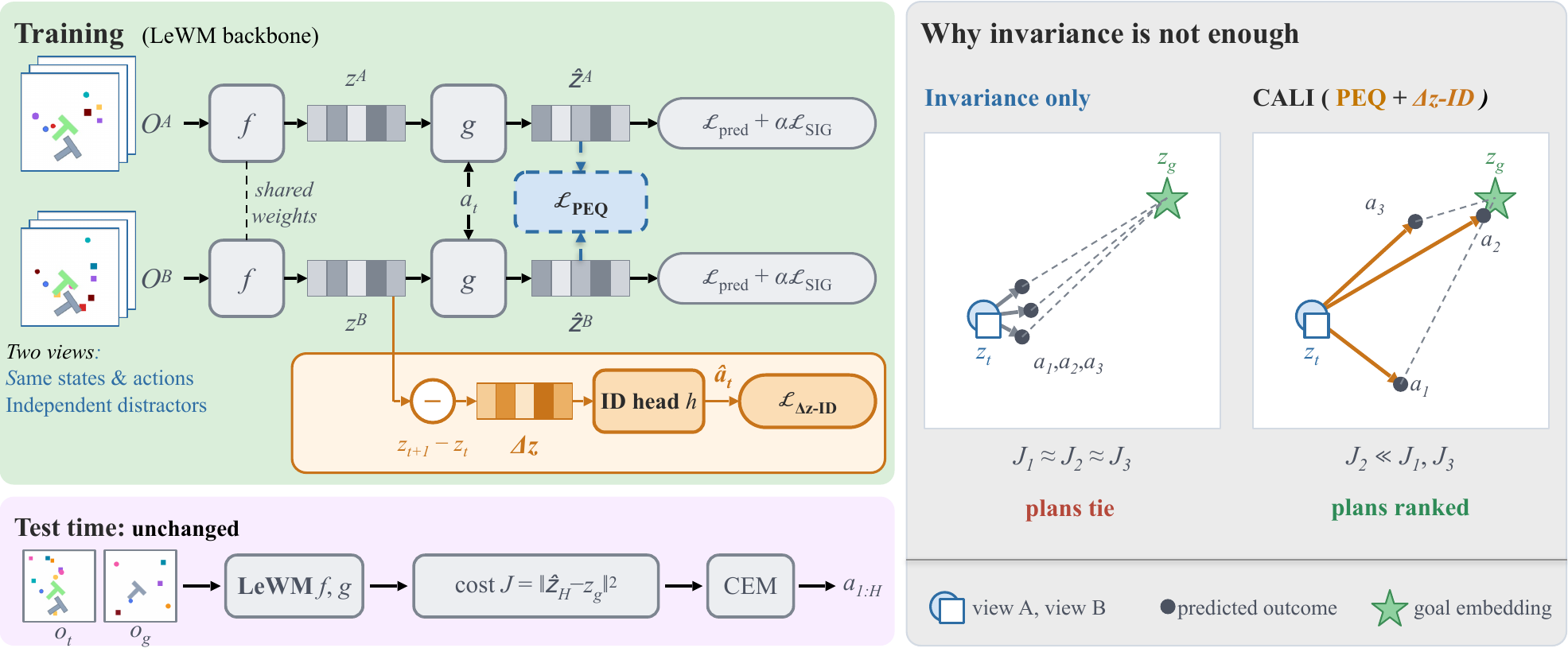}
\vspace{-1.4em}
\caption{\textbf{Control-Aware Latent Invariance (\method).} \emph{Upper left (training):} Two views of the same physical trajectory, with independent distractors, pass through a shared encoder $f$ and predictor $g$. Both receive the LeWM objective (\cref{eq:jepa}). PEQ (\cref{eq:peq}) aligns representations and predictions, while \did (\cref{eq:did}) encourages action-sensitive latent changes by predicting the executed action $a_t$ from $\Delta z = z_{t+1} - z_t$. The \did branch is drawn for one view for clarity but is applied to both. \emph{Lower left (inference):} The auxiliary heads are not required; only $f$ and $g$ are used, and CEM planning remains unchanged (\cref{eq:cost}). \emph{Right (intuition illustration):} An illustrative action-insensitive shortcut can assign similar costs to different actions. More generally, visual consistency does not guarantee that latent costs correctly rank physical outcomes.}
\label{fig:method}
\vspace{-12pt}
\end{figure*}

\smallskip\noindent\textbf{Overview.}
\Cref{fig:method} shows the training and planning pipeline.
We encode two renderings of the same physical trajectory with independent visual distractors, then train an action-conditioned latent predictor. Standard LeWM prediction is shared by all variants. 
Augmentation exposes the model to varying backgrounds, while predictive equivalence (PEQ) explicitly aligns corresponding states and predicted changes across views. 
CALI combines PEQ with latent-change inverse dynamics (\did),  encouraging the representation to preserve information about executed actions.
Only the encoder and predictor are used by the CEM planner at test time. The illustration also shows the central failure we study. Two views can agree even when different candidate actions receive nearly indistinguishable costs.

\subsection{JEPA World Models and Latent Planning}
\label{sec:jepa-planning}
An encoder maps images to latents $z_t=f(o_t)$, and a causal, action-conditioned predictor $g$ estimates future latents. LeWM optimizes
\begin{equation}
\mathcal{L}_{\mathrm{JEPA}}=\operatorname{MSE}(\hat z,z)+\lambda\mathcal{R}(z),
\label{eq:jepa}
\end{equation}
where $\operatorname{MSE}$ averages over predicted positions, coordinates,
and the batch, and $\mathcal R$ discourages collapse. LeWM uses
SIGReg~\cite{balestriero2025lejepa}. The controlled testbed also
considers VICReg-style VISReg~\cite{bardes2022vicreg}.
As in LeWM, neither predictions nor target embeddings are detached during
training. For goal image $o_g$, CEM~\cite{rubinstein1999cem} minimizes
\begin{equation}
J(a_{1:H})=\|\hat z_H(a_{1:H})-f(o_g)\|_2^2,
\label{eq:cost}
\end{equation}
where $\hat z_H$ is the predicted endpoint. The planner executes the first
actions and then replans. Prediction rewards predictable features,
but planning requires the latent cost to distinguish actions by their
physical consequences. Uncontrollable motion may distort this cost.

\subsection{Distractor Views and Invariance Learning}
\label{sec:invariance-method}

\smallskip\noindent\textbf{Distractor views and augmentation.}
We render each trajectory as views $A,B$ with identical physical states and actions but independently moving background sprites. The sprites
never occlude task-relevant pixels or alter the physics or goal.
The goal image has independently sampled sprites. Each six-frame clip
provides three four-frame windows per view, and the causal predictor
estimates three next-position targets in each window. Prediction MSE
and SIGReg are averaged across the six view-window pairs. Clean-data
LeWM receives two identical clean views. Training on independent
distractor views without an alignment loss defines our augmentation
baseline. It encourages robustness to appearance without directly
requiring action-sensitive transitions.

\smallskip\noindent\textbf{Predictive equivalence (PEQ).}
A head $q$ ($192{\to}128{\to}64$) produces $u_t^v=q(z_t^v)$. From matched histories $z^v_{0:2}$ and shared actions, the predictor rolls out three steps. Let $r_0^v=q(z_2^v)$, $r_h^v=q(\hat z_{2+h}^v)$, and $\delta_h^v=r_h^v-r_{h-1}^v$. The three terms align corresponding states, rollout predictions, and their increments across views. PEQ adds
\begin{equation}
\begin{aligned}
\mathcal L_{\mathrm{PEQ}}={}&\lambda_s\operatorname{MSE}_{t=0:5}(u_t^A,u_t^B)\\
&+\lambda_r\operatorname{MSE}_{h=1:3}(r_h^A,r_h^B)\\
&+\lambda_d\operatorname{MSE}_{h=1:3}(\delta_h^A,\delta_h^B)
+\lambda_q\mathcal R_q,
\end{aligned}
\label{eq:peq}
\end{equation}
\vspace{-5pt}

\smallskip\noindent Each MSE averages over its indexed steps, 64 coordinates, and the batch. The weights are $(\lambda_s,\lambda_r,\lambda_d,\lambda_q)=(1,1,0.5,0.09)$ for PEQ and zero otherwise. $\mathcal R_q$ applies SIGReg to the pooled views. The rollout branches share dropout masks and both receive gradients. PEQ uses no simulator state, object mask, or reward. Planning uses $z$ unless stated otherwise. 
PEQ constrains predictions of the same physical trajectory across visual views, but does not directly constrain the cost ordering of different action sequences. Consequently, cross-view agreement can be high even when latent costs poorly reflect physical outcomes. 

\subsection{Action Grounding and CALI Training}
\label{sec:cali}

\smallskip\noindent\textbf{Action grounding through latent changes.}
Following prior work~\cite{zhang2026deltajepa},
we use inverse dynamics on consecutive latent differences
to encourage the representation to preserve information
about executed actions. Unlike decoding actions from
concatenated latent states, this input emphasizes the
transition itself. 
The two-layer head $h_\Delta$ ($192{\to}384{\to}10$, SiLU) predicts each normalized action vector $\bar a_t\in\mathbb R^{10}$
from $z_{t+1}-z_t$ across five consecutive transitions:
\begin{equation}
\mathcal L_{\Delta z\text{-ID}}=\frac{1}{10}\sum_{v\in\{A,B\}}\sum_{t=0}^4
\operatorname{MSE}\!\left(h_\Delta(z_{t+1}^v-z_t^v),\bar a_t\right).
\label{eq:did}
\end{equation}
Each MSE averages over action coordinates and the batch.
The factor $1/10$ averages the two views and five transitions.
The auxiliary head is discarded after training.

\smallskip\noindent\textbf{CALI training objective.}
All methods share the objective
\begin{equation}
\mathcal L=\mathcal L_{\mathrm{pred}}+\alpha\mathcal L_{\mathrm{SIG}}+\mathcal L_{\mathrm{PEQ}}+\beta_\Delta\mathcal L_{\Delta z\text{-ID}},
\label{eq:cali_total}
\end{equation}
For the LeWM benchmark, $\alpha=0.09$ and $\beta_\Delta=0.05$ when \did is enabled, with $\beta_\Delta=0$ otherwise. CALI combines PEQ with \did. We also evaluate augmentation+\did as a control to isolate the effect of action grounding without explicit predictive equivalence. All methods use the same CEM planner.

\providecommand{\pendingvalue}[1]{\textcolor{red}{#1}}
\section{Experiments}
\label{sec:experiments}

\subsection{Research Questions}
\label{sec:rqs}

We study how visual invariance and action information affect latent
planning through four questions.

\smallskip \noindent\textbf{RQ1 (Failure).} How does uncontrollable visual motion
disrupt world-model representations and planning?
\par\noindent\textbf{RQ2 (Invariance).} Does agreement between views
preserve distinctions between candidate actions?
\par\noindent\textbf{RQ3 (Action grounding).} When does adding \did to
invariance training improve planning under unseen distractors?
\par\noindent\textbf{RQ4 (Plan ranking).} Do latent costs order candidate
plans according to their physical outcomes?

\smallskip \noindent In the remaining section, we first describe the tasks and evaluation protocol, then report planning
performance, ablations, and sensitivity tests. The ranking diagnostic
addressing RQ4 is presented in \cref{sec:diagnostic}.

\begin{table*}[t]
\centering
\small
\setlength{\tabcolsep}{5pt}
\begin{tabular}{lcccccc}
\toprule
 & \multicolumn{3}{c}{PushT} & \multicolumn{3}{c}{Two-Room (strong distractors)} \\
\cmidrule(lr){2-4} \cmidrule(lr){5-7}
Method & Clean & Seen & Held-out & Clean & Seen & Held-out \\
\midrule
LeWM, clean data & 92.0{\scriptsize$\pm$7.2} & 15.3{\scriptsize$\pm$4.3} & 16.9{\scriptsize$\pm$0.7} & 82.7{\scriptsize$\pm$3.1} & 63.4{\scriptsize$\pm$14.3} & 58.5{\scriptsize$\pm$11.7} \\
\quad + \did & \textbf{95.3}{\scriptsize$\pm$1.2} & 14.8{\scriptsize$\pm$0.4} & 16.3{\scriptsize$\pm$0.1} & 85.0{\scriptsize$\pm$1.4} & 68.5{\scriptsize$\pm$12.0} & 64.2{\scriptsize$\pm$12.6} \\
\addlinespace[2pt]
LeWM + augmentation & 92.7{\scriptsize$\pm$3.1} & 74.2{\scriptsize$\pm$1.7} & 80.1{\scriptsize$\pm$2.5} & \textbf{94.0}{\scriptsize$\pm$2.0} & 80.9{\scriptsize$\pm$1.2} & 89.4{\scriptsize$\pm$0.9} \\
\quad + concat-ID & 88.0{\scriptsize$\pm$2.0} & 77.8{\scriptsize$\pm$2.1} & 78.1{\scriptsize$\pm$1.4} & 94.0{\scriptsize$\pm$2.8} & 81.0{\scriptsize$\pm$0.4} & 88.8{\scriptsize$\pm$0.2} \\
\quad + \did  & 94.0{\scriptsize$\pm$5.7} & 84.1{\scriptsize$\pm$4.6} & 88.7{\scriptsize$\pm$1.7} & 92.7{\scriptsize$\pm$4.2} & 79.9{\scriptsize$\pm$3.4} & 89.5{\scriptsize$\pm$1.0} \\
\addlinespace[2pt]
PEQ (plan in $z$) & 72.7{\scriptsize$\pm$2.3} & 73.6{\scriptsize$\pm$2.9} & 72.2{\scriptsize$\pm$1.9} & 88.0{\scriptsize$\pm$2.0} & 86.3{\scriptsize$\pm$2.3} & 86.5{\scriptsize$\pm$1.7} \\
\rowcolor{green!10} \quad + \did (\textbf{Ours}) & 92.0{\scriptsize$\pm$5.3} & \textbf{90.4}{\scriptsize$\pm$6.9} & \textbf{90.2}{\scriptsize$\pm$6.2} & 90.0{\scriptsize$\pm$2.0} & \textbf{90.3}{\scriptsize$\pm$1.5} & \textbf{90.3}{\scriptsize$\pm$1.8} \\
\bottomrule
\end{tabular}
\vspace{-0.4em}
\caption{\textbf{CEM success (\%).} Each cell averages evaluation
conditions within a run and reports the mean$\pm$standard deviation
across runs. CALI and the augmentation+\did control use the same training views as their respective baselines. The highest means are bold.}
\label{tab:success}
\vspace{-12pt}
\end{table*}

\subsection{Datasets and Experimental Setup}
\label{sec:tasks}
\label{sec:protocol}

\smallskip\noindent\textbf{Controlled capture testbed.}
We use $64{\times}64$ PushT~\cite{florence2021ibc,chi2023diffusion}
with 2{,}000 random-waypoint episodes biased toward the block.
Independent circles and squares move along predictable periodic paths
with randomized phases. Models train and test with
$e\in\{0,2,4,8\}$ distractors. This setting isolates the effect of
inverse-dynamics objectives, representation probes, and capacity
controls.

\smallskip\noindent\textbf{Benchmark tasks and distractors.}
We evaluate expert-data PushT and Two-Room~\cite{maes2026lewm,maes2026swm,zhou2024dinowm}.
Training uses up to eight sprites from four families: static,
sinusoidal, wrap-around, and random walk. \emph{Seen} tests use these
families with four or eight sprites. \emph{Held-out} tests include five
new motion or appearance families with four, eight, or sixteen sprites,
as well as sixteen sprites from seen families. All sprites remain
behind task objects and leave the task physics unchanged. Two-Room
uses the same distractor strength.

\smallskip\noindent\textbf{Implementation and training.}
The capture testbed uses a ViT encoder with 256-dimensional latents
and a six-layer transformer predictor.
The benchmark uses LeWM's ViT-tiny at $224{\times}224$ with 192-dimensional
latents and SIGReg weight 0.09. All variants train on paired clips.
Clean LeWM duplicates the clean rendering, augmentation independently
samples distractors for each view, and PEQ also aligns representations
and predicted changes. The \did head is used only for training.
Benchmark models train for 10 epochs under the same schedule.

\smallskip\noindent\textbf{Planning and evaluation protocol.}
Benchmark CEM samples 300 plans for 30 iterations, retains 30 elites,
and replans over a five-step horizon for 50 execution steps.
Capture CEM uses 300 plans, 10 iterations, and the same horizon, with
20 execution steps. Each condition uses 50 evaluation episodes.
We first average evaluation conditions within each trained
model and then report means and standard deviations across
training runs (\cref{tab:success}).

\subsection{Main Results}
\label{sec:main-results}
\label{sec:invariance}

\smallskip\noindent\textbf{Unseen visual motion breaks clean-trained planning.}
On PushT, clean-trained LeWM falls from 92.0\% success on clean observations
to 16.9\% under held-out distractors (\cref{tab:success}), although the
physical task and goal do not change. Two-Room exhibits the same qualitative
failure (82.7\%$\to$58.5\%). These drops motivate training with
varied observations but do not tell us whether the model loses
control information or merely assigns unreliable costs to plans.
We examine these possibilities through ablations and ranking tests.

\smallskip\noindent\textbf{View agreement does not guarantee useful planning.}
On held-out PushT, augmentation restores 80.1\% success, while explicit
PEQ reaches 72.2\%. Yet PEQ increases cross-view plan-cost agreement
from 0.959 to 0.996 (\cref{tab:ranking-summary}). It also trails
augmentation on clean frames (72.7\% versus 92.7\%). Suppressing
distractor variation therefore does not ensure that candidate actions
remain usefully separated in latent space. The ablations below identify
one way this can happen.

\smallskip\noindent\textbf{Action grounding improves invariance-trained planning.}
On held-out PushT, \did improves augmentation from 80.1\% to 88.7\% and PEQ from 72.2\% to 90.2\%. However, adding \did to clean-trained LeWM yields only 16.3\% success, showing that action grounding alone does not provide distractor robustness. On Two-Room, \did barely changes augmentation (89.4\% to 89.5\%) but improves PEQ from 86.5\% to 90.3\% across all matched runs.
Compared with augmentation+\did, CALI achieves higher seen-distractor success on PushT (90.4\% versus 84.1\%) and Two-Room (90.3\% versus 79.9\%), with smaller gains on held-out distractors (90.2\% versus 88.7\% and 90.3\% versus 89.5\%).
These results suggest that the benefit of action grounding depends on the invariance objective, with larger improvements when combined with PEQ.
Together, these results highlight the complementary roles of distractor tolerance and action grounding in robust latent planning.

\subsection{Ablation Studies}
\label{sec:ablations}
\label{sec:did}
\label{sec:capture}

\begin{figure*}[t]
\centering
\includegraphics[width=\linewidth]{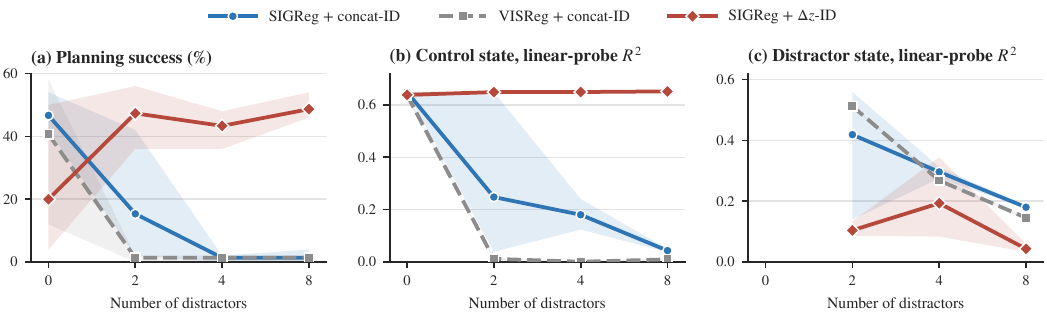}
\vspace{-1.6em}
\caption{\textbf{Predictable distractors capture the latent}
in controlled PushT. Training and test use matched sprite counts.
(a) CEM success, (b) control-state probe $R^2$, and (c) distractor-state
probe $R^2$. Unlike concat-ID, \did preserves decodable control state
and planning performance.}
\label{fig:capture}
\vspace{-0.8em}
\end{figure*}

\smallskip\noindent\textbf{Controlled inverse-dynamics comparisons.} The pure SIGReg JEPA achieves 12\% success on clean images ($\Rc=0.43$). Concat-ID, which predicts actions from $[z_t,z_{t+1}]$, improves this to 47\% ($\Rc=0.65$). Although concat-ID outperforms \did on clean images, the ordering reverses as distractors are introduced (\cref{fig:capture}).
With predictable distractors, $\Rc$ falls to 0.04 at $e=8$, while distractor state becomes decodable ($\Rx=0.42$ at $e=2$). With four distractors, \did\ reaches 43$\pm$6\% success and retains $\Rc=0.65$ (\cref{fig:capture,tab:capture-controls}). Increasing concat-ID training to 10k episodes also recovers $\Rc=0.65$, but planning success reaches only 8\%. A frozen DINOv2 encoder similarly retains decodable control state ($\Rc=0.63$) but achieves no planning success. Larger models also fail to recover planning. These results show that preserving decodable control information alone does not guarantee successful planning.

\smallskip\noindent\textbf{Does the inverse-dynamics input matter on benchmark PushT?}
We compare action prediction from concatenated latents with prediction from their difference under matched training conditions. On held-out distractors, concat-ID achieves 78.1\% success, below augmentation alone (82.7\%) and \did (87.2\%). Despite retaining highly decodable control state ($R^2=0.97$), concat-ID has lower ranking fidelity (0.67 versus 0.73 and 0.74, respectively). Its expert-outcome error on clean frames is also higher (0.27 versus 0.16 and 0.20). Together with the controlled testbed, these results reveal two distinct failures: distractors can suppress controllable-state information, while a representation that retains such information can still produce unreliable plan-cost rankings. This motivates the ranking-fidelity analysis in \cref{sec:diagnostic}.

\begin{table}[t]
\centering
\footnotesize
\setlength{\tabcolsep}{3pt}
\begin{tabular}{lcc}
\toprule
Capture model ($e{=}4$) & Success (\%) & $\Rc$ \\
\midrule
Pure SIGReg JEPA & 0 & 0.21 \\
SIGReg + concat-ID & 1 & 0.18 \\
VISReg + concat-ID & 1 & 0.00 \\
Frozen DINOv2 encoder & 0 & 0.63 \\
Concat-ID, 10k episodes & 8 & \textbf{0.65} \\
SIGReg + \did & $\mathbf{43}$ & \textbf{0.65} \\
\bottomrule
\end{tabular}
\caption{\textbf{Capture controls} with four distractors.
$\Rc$ denotes control-state probe $R^2$.}
\label{tab:capture-controls}
\vspace{-12pt}
\end{table}

\begin{figure*}[t]
\centering
\includegraphics[width=\linewidth]{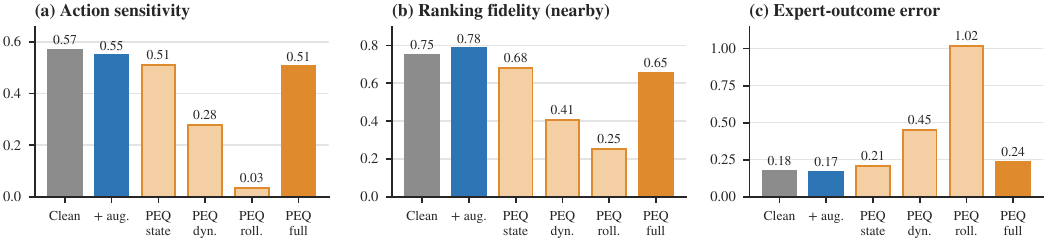}
\vspace{-1.6em}
\caption{\textbf{PEQ ablations} on clean PushT images.
We isolate state, increment (dyn.), and rollout alignment from
\cref{eq:peq}. Panels show (a) action sensitivity,
(b) ranking fidelity, and (c) expert-outcome error.}
\label{fig:peq_ablation}
\vspace{-12pt}
\end{figure*}

\smallskip\noindent\textbf{Which invariance terms weaken action information?}
Action sensitivity is the RMS deviation of 257 predicted plan endpoints from their mean for each start state. Expert-outcome error is the RMS latent-coordinate distance between the predicted expert endpoint and the encoded recorded goal frame 25 steps later. Both metrics average over 300 start states and are normalized by the RMS spread of their start embeddings. Higher sensitivity indicates stronger responses to candidate actions, while lower error indicates more accurate outcome prediction. Figure~\ref{fig:peq_ablation} evaluates these ablations on clean PushT images. Rollout-only PEQ nearly eliminates action sensitivity (0.035 versus 0.548 for augmentation) and increases expert-outcome error to 1.02. Full PEQ retains much of the action sensitivity (0.51 versus 0.55), but its ranking fidelity remains lower (0.65 versus 0.78). Thus, action-conditioned differences can remain present without producing latent costs that correctly order their physical consequences.

\begin{table}[t]
\centering
\small
\setlength{\tabcolsep}{4pt}
\begin{tabular}{lcc}
\toprule
 & \multicolumn{2}{c}{Held-out PushT success (\%)} \\
\cmidrule(lr){2-3}
Method & Plan in $z$ & Plan in $q$ \\
\midrule
PEQ & $72.2{\pm}1.9$ & $68.4{\pm}1.8$ \\
\rowcolor{green!10} PEQ + \did (\textbf{Ours}) & $\mathbf{90.2}{\pm}6.2$ & $\mathbf{87.1}{\pm}2.6$ \\
\bottomrule
\end{tabular}
\caption{\textbf{PEQ planning space.} Projecting predictions
and goals into invariant $q$ does not improve held-out PushT success.}
\label{tab:planning-space}
\vspace{-12pt}
\end{table}

\smallskip\noindent\textbf{Planning in the aligned versus original latent space.}
PEQ aligns $q(z)$ but normally plans in $z$. Planning directly in the aligned $q$ space also underperforms for both PEQ variants (\cref{tab:planning-space}). The discrepancy is therefore not resolved by simply switching the planner's distance metric to the aligned projection. More generally, these ablations show why cross-view consistency should be checked alongside action sensitivity and downstream planning, rather than treated as an end metric.

\subsection{Sensitivity and Representation Diagnostics}
\label{sec:beyond}

\smallskip\noindent\textbf{Sensitivity to nuisance strength.}
On Two-Room, as held-out distractors increase from four to 64 sprites, clean-trained LeWM declines from 68.0\% to 34.7\%, while PEQ remains at 85.3--88.0\% and PEQ+\did maintains 90.0--90.7\% success (\cref{tab:two-sev}). The improvement also holds with larger sprites.
These results show that action grounding consistently improves PEQ's planning success across distractor severities, including levels beyond the training range.

\begin{table}[t]
\centering
\footnotesize
\setlength{\tabcolsep}{5pt}
\begin{tabular}{lccc}
\toprule
Two-Room model & 4 sprites & 8 sprites & 16 sprites \\
\midrule
LeWM, clean & 68.0{\scriptsize$\pm$14.4} & 60.0{\scriptsize$\pm$18.3} & 48.7{\scriptsize$\pm$13.6} \\
PEQ & 87.3{\scriptsize$\pm$2.3} & 85.3{\scriptsize$\pm$3.1} & 86.7{\scriptsize$\pm$1.2} \\
\rowcolor{green!10} PEQ + \did(\textbf{Ours}) & \textbf{90.7}{\scriptsize$\pm$1.2} & \textbf{90.0}{\scriptsize$\pm$2.0} & \textbf{90.7}{\scriptsize$\pm$3.1} \\
\midrule
Two-Room model & 32 sprites & 64 sprites & 8 large \\
\midrule
LeWM, clean & 38.0{\scriptsize$\pm$2.0} & 34.7{\scriptsize$\pm$9.0} & 43.3{\scriptsize$\pm$7.6} \\
PEQ & 86.0{\scriptsize$\pm$0.0} & 88.0{\scriptsize$\pm$2.0} & 86.0{\scriptsize$\pm$2.0} \\
\rowcolor{green!10} PEQ + \did(\textbf{Ours}) & \textbf{90.0}{\scriptsize$\pm$0.0} & \textbf{90.0}{\scriptsize$\pm$0.0} & \textbf{90.7}{\scriptsize$\pm$1.2} \\
\bottomrule
\end{tabular}
\vspace{-0.35em}
\caption{\textbf{Effect of action grounding on PEQ under increasing distractor severity.} CEM success (\%) on Two-Room with held-out bouncing sprites. Training uses at most eight sprites. The final column evaluates eight larger sprites (8--12\,px).}
\label{tab:two-sev}
\vspace{-12pt}
\end{table}

\smallskip\noindent\textbf{Limits of linear representation probes.}
Adding \did raises clean-image control-state probe $R^2$
from 0.97 to 0.99 with augmentation and from 0.86 to 0.95 with
PEQ. Yet clean-trained LeWM retains decodable control state on held-out eight-sprite texture frames ($\Rc=0.84\pm0.02$, versus $0.86\pm0.01$ on clean frames), while its mean planning success across held-out conditions is only 16.9\%.

\smallskip\noindent\textbf{Photometric transfer and remaining limitations.}
At half-strength tint, PEQ+\did achieves 85.3\% on PushT versus
68.0\% for PEQ. Augmentation changes from 75.3\% to 76.0\%
with \did. Transfer to photometric changes is not uniform,
and the strongest brightness shift remains difficult.
Longer goals are also challenging. At a 75-step offset, both
augmentation variants fall below 30\%. These limits motivate
examining latent plan costs directly in next section.
\providecommand{\pendingvalue}[1]{\textcolor{red}{#1}}
\section{Ranking Fidelity: What the Planner Uses}
\label{sec:diagnostic}

\begin{figure*}[t]
\centering
\includegraphics[width=\linewidth]{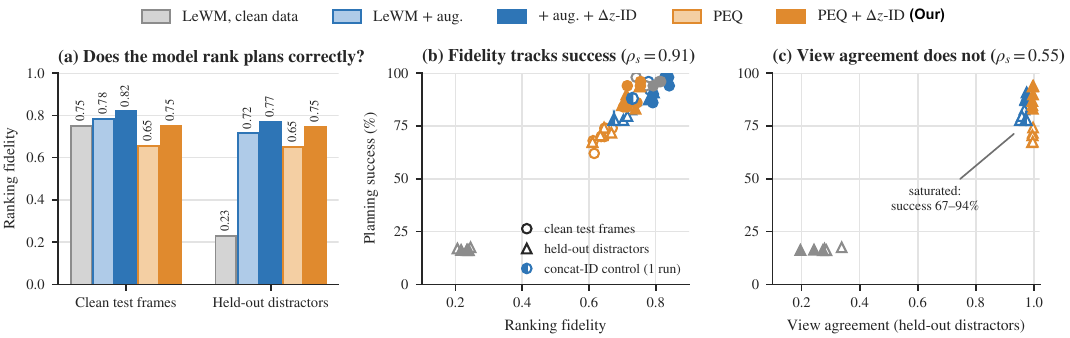}
\vspace{-1.6em}
\caption{\textbf{Plan-cost diagnostics on PushT.}
(a) Spearman correlation between latent and physical costs of nearby
candidate plans. (b) Ranking fidelity and CEM success across 52
model-condition evaluations ($\rho=0.91$). (c) Cross-view plan-cost
agreement and success across 26 held-out evaluations ($\rho=0.55$).
Agreement is close to one for distractor-trained models even though
their success rates differ substantially. Circles indicate clean
evaluations, triangles indicate held-out distractors, and filled
markers denote \did variants.}
\label{fig:ranking}
\vspace{-12pt}
\end{figure*}

\smallskip\noindent\textbf{Evaluation protocol.}
Cross-view agreement measures consistency, not whether a planner can
choose useful actions. Linear probes measure decodability, while CEM
chooses actions by ranking the costs in \cref{eq:cost}.
Following the plan-ranking perspective of~\cite{wang2026dalewm},
we compare latent costs with physical outcomes. From each of 300
PushT start states, we set a goal 25 dataset steps ahead and construct
257 plans. The bank contains the expert plan, 96 perturbations at
three noise scales (\emph{nearby}), and 160 samples from CEM's
initial distribution (\emph{random}). We execute all candidates
from the same simulator state, giving 77{,}100 executions.
The physical cost combines final position and angle errors
normalized by their success thresholds. We score the same actions
with the predicted latent cost. \emph{Ranking fidelity} averages
the per-state Spearman correlations between latent and physical
costs for nearby plans. \emph{One-shot success} measures whether
the lowest-cost candidate succeeds in the simulator.
Simulator outcomes are used for evaluation only.

\smallskip\noindent\textbf{Ranking fidelity versus view agreement.}
With held-out distractors, clean-trained LeWM's nearby-plan fidelity
falls from 0.75 to 0.23 (\cref{fig:ranking}a).
On clean frames, PEQ ranks plans worse than augmentation (0.65
versus 0.78), with a paired per-state difference of $-0.130$
and a 95\% bootstrap interval of $[-0.146,-0.115]$.
Adding \did improves held-out fidelity from 0.72 to 0.77 with
augmentation and from 0.65 to 0.75 with PEQ, consistent with
their closed-loop improvements (\cref{tab:success,tab:ranking-summary}).
Across all 52 evaluations, ranking fidelity correlates with CEM success at $\rho=0.91$ (\cref{fig:ranking}b). On the same 26 held-out evaluations, ranking fidelity correlates more strongly with success than view agreement ($\rho=0.94$ versus $0.55$), with a paired bootstrap difference of $0.39$ (95\% CI $[0.08,0.79]$). Among the 20 invariance-trained evaluations, view agreement is nearly saturated and has little association with success ($\rho=0.04$), whereas ranking fidelity remains strongly associated ($\rho=0.90$).
These are descriptive correlations over overlapping models and evaluation conditions, not independent estimates of predictive performance.

\smallskip\noindent PEQ achieves nearly perfect agreement across visual views, yet its costs rank physical outcomes worse than those of action-grounded variants. \did improves plan ranking while changing agreement only slightly. Thus, agreement measures stability across views, whereas ranking fidelity tests whether latent costs favor physically useful actions.

\smallskip\noindent\textbf{Beyond expert-like candidate plans.}
On held-out PushT, \did improves random-plan fidelity from 0.47 to 0.57 with augmentation and from 0.41 to 0.50 with PEQ (\cref{tab:ranking-summary}). Although augmentation+\did achieves higher ranking fidelity than CALI on nearby and random plans, CALI has higher one-shot success. This shows that better overall plan ranking does not necessarily yield better selection of a successful plan.

\begin{table}[t]
\centering
\scriptsize
\setlength{\tabcolsep}{2.7pt}
\adjustbox{max width=\columnwidth}{%
\begin{tabular}{lcccc}
\toprule
Held-out PushT & Nearby & Random & One-shot & View agree. \\
\midrule
LeWM, clean & 0.23 & 0.23 & 13 & 0.301 \\
Augmentation & 0.72 & 0.47 & 66 & 0.959 \\
\quad + \did & \textbf{0.77} & \textbf{0.57} & 76 & 0.972 \\
PEQ & 0.65 & 0.41 & 66 & 0.996 \\
\rowcolor{green!10} \quad + \did (\textbf{Ours}) & 0.75 & 0.50 & \textbf{79} & \textbf{0.997} \\
\bottomrule
\end{tabular}}
\vspace{-0.35em}
\caption{\textbf{What the planner's cost captures} on held-out PushT.
Nearby and Random give the Spearman correlation between latent and
physical costs over two candidate sets. One-shot is the success
rate (\%) of the lowest-cost candidate. View agreement compares
costs from clean and distracted renderings. }
\label{tab:ranking-summary}
\vspace{-12pt}
\end{table}

\smallskip\noindent\textbf{Scope and limitations of ranking fidelity.}
Ranking fidelity evaluates a fixed bank of candidate plans,
whereas CEM repeatedly replans from newly reached states.
For example, augmentation achieves 66\% one-shot success on the
bank (\cref{tab:ranking-summary}) and 80.1\% closed-loop CEM success
(\cref{tab:success}). These measure different decisions and
should be interpreted together. The fixed bank does not cover
every state visited during closed-loop execution.

\smallskip\noindent Cross-view agreement measures whether visual distractors change latent costs, while linear probes measure whether
control state remains decodable. Neither directly evaluates
the plan ordering that CEM uses in \cref{eq:cost}.
The concat-ID control illustrates this gap. Despite retaining
decodable control state, it ranks candidate plans worse
and achieves lower planning success than the matched
\did model. Ranking fidelity instead evaluates whether
latent costs prefer physically useful plans.
\section{Limitations and Conclusion}
\label{sec:conclusion}

\noindent\textbf{Limitations.}
Our evaluation focuses on synthetic, non-occluding visual
distractors in simulated control tasks. The results establish
robustness to the tested nuisance dynamics but do not imply
robustness to arbitrary appearance changes, occlusion, or
real-world deployment. The benchmarks also use a fixed
training budget, and the matched concat-ID comparison
remains preliminary. Ranking fidelity requires simulator
access to physical outcomes and complements rather than
replaces closed-loop evaluation.

\smallskip
\noindent\textbf{Conclusion.}
We studied why visual invariance alone is insufficient for planning with JEPA world models. Our experiments reveal two distinct failures. Distractors can displace information about controllable state, while visually consistent representations can still misrank candidate actions even when that state remains decodable. We propose CALI, which combines cross-view predictive equivalence with latent-change action grounding. The combination improves planning under seen and held-out distractors without modifying the planner.
It improves held-out planning performance, particularly when paired with predictive equivalence, without changing the planner. The ranking analysis further shows why representation consistency and state decodability cannot substitute for evaluating the costs used in action selection. Together, these findings identify preservation of useful action-conditioned cost structure as a key requirement for
robust latent planning.

\clearpage
\section*{LLM Usage Statement}

Generative AI tools, including OpenAI's GPT-6~\cite{openai2026gpt6} and Anthropic's Claude Opus 5.5~\cite{claudecode} and Anthropic's Claude Opus 5.5, were used to support brainstorming, language refinement, code organization, figure assistance and advanced proofreading of this manuscript. 
All core ideas, analyses, and intellectual contributions in this work originate solely from the authors rather than from generative AI outputs. The authors assume complete accountability for the accuracy, integrity, and originality of the entire manuscript.
{
    \bibliographystyle{ieeenat_fullname}
    \bibliography{refs}
}


\end{document}